\documentclass[acmsmall,screen,nonacm]{acmart}
\setcopyright{none}
\makeatletter
\@ifundefined{hyxmp@parse@acmart}{}{\let\hyxmp@parse@acmart\relax}
\makeatother
\usepackage{amsmath,amsthm,mathtools,booktabs,tabularx,array,enumitem,microtype}
\usepackage{flafter}
\usepackage{tikz,pgfplots}
\pgfplotsset{compat=1.18}
\usetikzlibrary{arrows.meta,positioning,calc,fit,shapes.geometric}
\newcolumntype{Y}{>{\raggedright\arraybackslash}X}
\newtheorem{definition}{Definition}
\newtheorem{proposition}{Proposition}
\newcommand{\catalog}{\mathcal C}
\newcommand{\supports}{\mathcal F}
\newcommand{\accept}{\operatorname{Accept}}
\newcommand{\runpolicy}{\operatorname{Run}}

\setlist[itemize]{leftmargin=1.3em}
\setlist[enumerate]{leftmargin=1.5em}
\hypersetup{hidelinks,keeppdfinfo,
  pdftitle={Dependency-Complete Tool Discovery for Enterprise AI Agents},
  pdfauthor={Genliang Zhu, Ziyuan Wang, Xiaobo Chen, Chu Wang},pdfcreator={LaTeX}}
\title[Dependency-Complete Tool Discovery]{Dependency-Complete Tool Discovery for Enterprise AI Agents}
\author{Genliang Zhu}
\affiliation{\institution{Accentrust}\city{Vancouver}\country{Canada}}
\affiliation{\institution{Georgia Institute of Technology}\city{Atlanta}\state{Georgia}\country{USA}}
\author{Ziyuan Wang}
\affiliation{\institution{Duke University}\city{Durham}\state{North Carolina}\country{USA}}
\author{Xiaobo Chen}
\affiliation{\institution{University of Massachusetts Amherst}\city{Amherst}\state{Massachusetts}\country{USA}}
\author{Chu Wang}
\affiliation{\institution{Accentrust}\city{Vancouver}\country{Canada}}
\affiliation{\institution{University of Illinois Urbana-Champaign}\city{Urbana}\state{Illinois}\country{USA}}
\authorsaddresses{Correspondence: \texttt{research@accentrust.com}.}

\date{}

\begin{document}
\newcommand{\StudyCaseCount}{72}
\newcommand{\StudyAssignmentCount}{432}
\newcommand{\StudyPhaseAssignmentCount}{864}
\newcommand{\StudyTaskStructureCount}{3}
\newcommand{\StudyChangeBlockCount}{18}
\newcommand{\StudyMethodCount}{6}
\newcommand{\StudyMultiRoundLexicalOldSuccesses}{36}
\newcommand{\StudyMultiRoundLexicalOldSupported}{36}
\newcommand{\StudyMultiRoundLexicalNewSuccesses}{30}
\newcommand{\StudyMultiRoundLexicalNewSupported}{30}
\newcommand{\StudyStateDependencyExpansionOldSuccesses}{72}
\newcommand{\StudyStateDependencyExpansionOldSupported}{72}
\newcommand{\StudyStateDependencyExpansionNewSuccesses}{60}
\newcommand{\StudyStateDependencyExpansionNewSupported}{60}
\newcommand{\StudyCachedDependencyExpansionOldSuccesses}{72}
\newcommand{\StudyCachedDependencyExpansionOldSupported}{72}
\newcommand{\StudyCachedDependencyExpansionNewSuccesses}{60}
\newcommand{\StudyCachedDependencyExpansionNewSupported}{60}
\newcommand{\StudyHistoryConditionedRetrievalOldSuccesses}{36}
\newcommand{\StudyHistoryConditionedRetrievalOldSupported}{36}
\newcommand{\StudyHistoryConditionedRetrievalNewSuccesses}{30}
\newcommand{\StudyHistoryConditionedRetrievalNewSupported}{30}
\newcommand{\StudyFullRediscoveryOldSuccesses}{72}
\newcommand{\StudyFullRediscoveryOldSupported}{72}
\newcommand{\StudyFullRediscoveryNewSuccesses}{60}
\newcommand{\StudyFullRediscoveryNewSupported}{60}
\newcommand{\StudyIncrementalCompletionOldSuccesses}{72}
\newcommand{\StudyIncrementalCompletionOldSupported}{72}
\newcommand{\StudyIncrementalCompletionNewSuccesses}{60}
\newcommand{\StudyIncrementalCompletionNewSupported}{60}

\begin{abstract}
Tool retrieval can identify a relevant operation while omitting the prerequisites or completion evidence required to finish a task. We formulate version-conditioned executable support and implement dependency-guided discovery with source-bound index reuse. A finite study covers 72 contexts, six methods, and two exposure budgets, yielding 864 old/new records. A separate source-derived study executes public ticket, trading, retail, and airline tool bodies with Qwen3-32B and Llama-3.1-70B-Instruct: 24 held-out roots, seven canonical methods, 336 lifecycles, and 1,008 assigned model calls. Full rediscovery and simple caching with incremental completion expose support for every feasible revised root. Their revised goal completions are 19/24 versus 18/24 for Qwen and 6/24 for both under Llama. Caching reduces logical indexing input by 35.93\%, while actual planner input tokens are nearly equal or higher. A 256-lifecycle CPU supplement exercises mixed-scope catalogs above the 24-tool exposure cap and retains equal feasible-task completion across the two methods. Independent replay checks source-bound exposure, native state transitions, finite infeasibility, and lifecycle cost. The results distinguish capability discovery from successful model execution and identify the separate costs of current-candidate reuse and finite support certification.
\end{abstract}

\maketitle
\section{Introduction}

A tool can be relevant to a request without making the request executable.
Consider an agent asked to create an invoice. The catalog contains an invoice
creation operation, but the agent may first need to resolve a customer, obtain a
current business attribute, establish a prerequisite, or retrieve evidence of
completion. If these operations are absent from the discovered subset, a highly
ranked primary operation does not yield a completed task. Conversely, a customer
identifier already available in the current state can make a lookup unnecessary,
and an authoritative completion receipt can make a separate status query
unnecessary. The appropriate tool set therefore depends on both the available
implementations and the state in which the task begins.

This problem becomes more demanding when catalogs evolve. A previously valid
tool path can cease to work because an implementation is removed, an additional
prerequisite is introduced, or a completion response changes. A replacement
path may remain available. The task and the authorization policy can be
unchanged while the relationship between a retrieved subset and an executable
workflow changes. Reusing an old tool set is then a semantic decision, not merely
an index-cache optimization.

Existing research already establishes the importance of joint tool selection.
COLT studies completeness-oriented retrieval, while HYSET scores tool sets
through query-conditioned hyperedges~\cite{qu2024colt,hong2026hyset}. Graph and
history-based approaches explicitly model dependencies~\cite{gao2025tgr,
chen2026gtool,patel2026dtdr,bansal2025ego}. ToolOmni and AutoTool study proactive
retrieval and dynamic selection with execution feedback~\cite{huang2026toolomni,
zou2026autotool}; Evoflux repairs executable workflows in live tool
environments~\cite{bhandari2026evoflux}. These results establish a substantial
foundation. The question pursued here is how to evaluate and repair the
\emph{support provided by a discovered set} under controlled catalog revisions,
without treating one reference sequence as the only correct implementation or
giving a repair method privileged access to task answers.

We use a task-support definition that admits alternative implementations and
state-dependent prerequisites. A supporting set contains a policy that reaches
the required business state while satisfying applicable evidence and process
obligations. The definition distinguishes support from execution: a set may
contain a solution that a particular planner does not find, and tools discovered
after an invalid call cannot retrospectively legalize that call. It also
distinguishes a proven absence of a solution from incomplete information and
exhaustion of a discovery budget.

The method combines ordinary candidate retrieval with visible-contract analysis
and incremental repair. It retains cached information whose source bindings
remain valid, invalidates changed information, and discovers missing operations
using the same observable contracts and planning checks available to a full
rediscovery control. The planner, executor, parameter binding, and task
acceptance conditions are fixed in the controlled comparison. Incremental
discovery receives no additional oracle about required tool names, reference
plans, or final success.

The empirical scope is an enumerated finite-state study with accurate, commonly visible
contracts. It isolates prerequisite conjunctions, alternatives, initial-state
conditions, completion evidence, prescribed ambiguous-response branches, and
catalogs with no solution. An independent implementation replays the execution
and recomputes acceptance and costs. The study treats variants of one change as
variants, rather than as independent enterprise tasks, and separates method
costs from the evaluator's work. Natural-language contract inference and
language-model execution are distinct evaluation conditions; the deterministic
results reported here describe the implemented finite mechanism.

The paper makes three contributions:
\begin{enumerate}
  \item A state-dependent task-support formulation and evaluation protocol for
  versioned, commonly authorized catalogs, with multiple valid tool sets and
  separate unknown, budget, and infeasibility outcomes.
  \item A controlled decomposition of source-bound retention and complete-catalog
  certification, using discovery procedures that share public information,
  planning components, and resource accounting. The simple cache matches the
  combined procedure's completion, while complete fallback additionally resolves
  12 unknown cases in the full-exposure frame.
  \item An independently replayed measurement of completion, structural support,
  and lifecycle resources across finite and source-derived layers. Post-hoc
  native-state traces distinguish first goal reach from final goal retention,
  while paired outcomes separate indexing reuse from model task quality.
\end{enumerate}

The research questions ask whether a discovered subset supports the task
(RQ1), how revisions affect repair and rediscovery (RQ2), how discovery costs
relate to completion (RQ3), and which evaluation conditions are necessary for
transfer to larger, less fully specified catalogs (RQ4). The finite matrix addresses the first three under accurate contracts. The source-derived model layer and larger-catalog CPU panel extend all four questions with actual public tool execution, while retaining distinct provenance, costs, and denominators.

\section{Related Work}

\subsection{Tool relevance and set completeness}
ToolRet demonstrates that general-purpose retrieval performance does not
directly translate into reliable tool retrieval~\cite{shi2025toolret}.
ToolRerank studies adaptive and hierarchy-aware reranking~\cite{zheng2024toolrerank}.
Re-Invoke expands tool descriptions and rewrites invocation queries, while
Tool-REX addresses under-documentation through document
expansion~\cite{chen2024reinvoke,lu2026toolrex}. These approaches motivate strong
retrieval controls and explicit accounting for query generation, indexing, and
document expansion. Their role here is not to establish that a retrieved set is
an executable business workflow.

COLT evaluates completeness-oriented retrieval using coverage of annotated
tools~\cite{qu2024colt}. HYSET models set-level relevance and cardinality through
hyperedge prediction~\cite{hong2026hyset}. ToolWeaver incorporates collaborative
semantics into scalable tool use~\cite{fang2026toolweaver}. These methods make
joint selection a direct research subject. Our evaluation adds current-state
semantics and controlled version pairs, and distinguishes coverage of a
reference set from support for at least one valid implementation.

Expanded annotations reveal that multiple tool combinations can be
correct~\cite{zhu2026tooleq}. This is an important evaluation boundary: missing a
tool from a particular reference sequence is not necessarily a task failure.
Conversely, retrieving every annotated tool does not establish valid arguments,
applicable prerequisites, or correct final state. The finite evaluator therefore
checks transitions and acceptance independently of reference-sequence identity.

\subsection{Dependencies, dynamic selection, and execution}
Tool Graph Retriever directly addresses missing dependency tools through a
learned dependency graph~\cite{gao2025tgr}. GTool uses request-specific tool
graphs~\cite{chen2026gtool}. Enterprise ego-graph retrieval combines semantic and
lexical entry points with tool relations~\cite{bansal2025ego}. Dynamic Tool
Dependency Retrieval conditions candidate retrieval on predicted calling
history~\cite{patel2026dtdr}; its principal planning setup does not interleave
actual function execution with plan construction. These are direct precedents
for dependency-aware discovery, not merely background retrieval systems.

ToolOmni combines proactive tool retrieval and grounded
execution~\cite{huang2026toolomni}. AutoTool optimizes dynamic tool selection and
evaluates an expanded catalog containing unseen tools~\cite{zou2026autotool}.
Evoflux evolves executable workflows using schema and dependency checks together
with execution feedback~\cite{bhandari2026evoflux}. Its live MCP setting prevents
classifying it as a purely static method. Our controlled comparison instead
holds the planner and execution components fixed, changes catalog semantics
between episodes, and attributes differences to discovery and reuse strategies.
An original end-to-end system and a retrieval-component adaptation answer
different comparison questions and must be reported separately.

The experiments implement descriptive controls, not unqualified reproductions
of these named systems. A graph-expansion control shares a general design idea
with several predecessors but does not inherit their learned representations,
training corpora, or reported performance. Accordingly, the evidence compares
the implemented discovery procedures rather than claiming superiority over
unexecuted published algorithms.

\subsection{Planning, service composition, and incremental search}
Prerequisites, effects, alternatives, and information-gathering actions have
established planning foundations. Estimated-regression planning for web
services represents conjunctive conditions and alternative ways of satisfying
them~\cite{mcdermott2002regression}. HTN service composition distinguishes
information acquisition from world-changing services~\cite{sirin2004htn}.
The use of AND and OR dependencies here is an application of that foundation,
not a new planning formalism.

D* Lite and Lifelong Planning A* show how reusable search information can be
updated when a graph changes~\cite{koenig2002dlite,koenig2004lpa}. Their shortest
path guarantees concern particular search problems and cost assumptions. A
tool-discovery cache additionally has source versions, observation-dependent
applicability, and evidence obligations. We therefore do not transfer a
shortest-path optimality theorem to the discovery method. The relevant design
principle is to invalidate dependencies affected by changes and compare the
resulting cumulative work with a fully informed reconstruction control.

\subsection{Stateful evaluation and catalog interfaces}
AppWorld evaluates interactive agents against controllable application states
and task-specific checks~\cite{trivedi2024appworld}. It motivates verification of
business outcomes and collateral changes instead of relying exclusively on an
agent's completion statement. Its task and API asset terms are separate from
the rights attached to source code; no protected upstream task content is
redistributed as part of this study.

The MCP tool interface specifies discovery, pagination, schemas, and optional
catalog-change notifications~\cite{mcp2025tools}. It does not itself specify a
complete business dependency relation or an atomic snapshot spanning discovery
and execution. Our version bindings and transition contracts are explicit study
inputs. Public schema material, such as the official Petstore
example~\cite{swagger2025petstore}, is interface provenance, not evidence of
naturally occurring enterprise revisions or live business execution.

\section{Task Support in a Versioned Catalog}

\subsection{Common authorization and observations}
Let $P$ be a fixed authorization policy and let $\catalog_v$ contain the tools
that are both authorized and available in catalog version $v$. All methods
access the same catalog through the same interfaces and budgets. Authorization
is a property of the common experimental frame, not a treatment that changes
between retrieval methods. An operation excluded from this frame cannot count
as a convenient replacement.

A task $q$ specifies a desired business condition and applicable process and
evidence obligations. Let $I_0$ be the initial public observation and $B(I_0)$ the
set of complete initial states compatible with it. A full state can include
information that is not available to the method. The finite experiments use the
fully observable specialization; the more general definition makes the
observation boundary explicit.

Each tool has an identity, a source-version binding, input and output types,
prerequisites, effects, and declared error behavior. An action is applicable
when its arguments are valid and its prerequisites hold. Effects can add or
remove facts. A tool's description is not an authoritative claim that an action
has already succeeded. Normal outputs and errors enter the observable history
only after a call takes place.

Let $\Omega$ describe the environmental cases covered by an evaluation condition
and let $H$ bound the number of actions. A policy $\pi$ selects an action or a
terminal response using only the observed history, and $\Pi_H(S)$ is the family
of such policies restricted to tool identities in $S$. The evaluator's
$\accept$ predicate checks final business state, evidence validity, and process
constraints, including duplicate effects where relevant.

\begin{definition}[Task-supporting set]
The task-supporting subsets of a catalog are
\begin{equation}
\begin{aligned}
\supports(q,I_0,\catalog_v,\Omega,H)=\bigl\{S\subseteq\catalog_v:\quad &\\
\exists\pi\in\Pi_H(S),\quad \forall s\in B(I_0),\ \forall\omega\in\Omega,\quad &\\
\accept\bigl(q,\runpolicy(\pi,s,\omega)\bigr)=1\bigr\}.\quad &
\end{aligned}
\label{eq:support}
\end{equation}
\end{definition}

The same policy must work across states compatible with the public observation
and across the declared environmental cases. The quantifier order prevents
selecting a different reference solution after the evaluator has inspected a
hidden initial state. In the implemented specialization, $B(I_0)$ is a singleton
and actions follow deterministic public contracts. A prescribed missing-receipt
condition is a separately enumerated context, not a claim about every possible
third-party failure. A multi-case robust policy evaluation is a distinct
condition from a single observed execution.

\subsection{Support, discovery time, and execution}
Support concerns what a set can enable, not what an executor actually did.
Let $S_k$ be the set exposed by discovery step $k$. The executed action at step
$k$ must use a tool already exposed at that step, with a currently valid source
binding. The final union $\bigcup_k S_k$ can be evaluated for retrospective
support potential, but that potential does not repair earlier missing
prerequisites or retrospectively authorize unavailable actions.

Reference-set recall is also distinct from support. If a task can be performed
through either a lookup-and-create path or a current-identifier-and-create path,
both can be accepted. If a receipt already provides the required evidence,
adding a query is not a semantic requirement. The evaluator checks the actual
condition rather than enforcing the union of every conceivable dependency.

\begin{proposition}[Semantic extension]
For fixed $q,I_0,\catalog_v,\Omega,H$, if $S\in\supports$ and
$S\subseteq S'\subseteq\catalog_v$, then $S'\in\supports$.
\end{proposition}
\begin{proof}
The witnessing policy for $S$ is also a policy over $S'$, because it can ignore
the additional tools. Its observations, actions, and acceptance do not change.
\end{proof}

This property concerns available capabilities. It is not a monotonicity result
for bounded prompts or retrieval costs: exposing additional descriptions can
consume a budget or change a planner's behavior. The experiments consequently
report support, actual acceptance, and exposure costs separately.

\subsection{Three distinct reasons to stop}
An agent can find a candidate plan, prove infeasibility within a complete finite
model, or stop because information or budget is insufficient. The latter two
causes are not interchangeable. Failure to find a plan in an exposed subset
does not establish that the whole authorized catalog lacks a solution.

Infeasibility has a precise scope only when the full catalog and complete
transition semantics have been examined by a complete bounded search. A
partially described or open-world catalog supports an unknown outcome, not a
global nonexistence theorem. A budget failure remains in the experimental
denominator and is not relabeled as a correct rejection.

\subsection{Revision and reuse}
A catalog revision changes available implementations or their public contracts
without changing $q$ or $P$. The main study applies revisions between episodes.
The new episode begins from its specified initial state; the evaluator does not
carry over an old invoice, grant, or shipment as evidence of new completion.
What can be carried over is discovery information whose source and applicability
remain valid. Cached facts about an old execution are not interchangeable with
current facts about a new task.

A valid reuse decision binds the cached tool identity to its current contract
and rechecks applicability against the current state. Checking only the primary
operation's name does not validate its prerequisite providers or evidence path.
Versions and complete contracts are therefore recorded along with cached
descriptions, while the full rediscovery control receives the same version
information and planning checks. Execution observations are recorded during
path replay; they do not trigger another discovery round in this implementation.

\section{Dependency-Guided Discovery and Repair}

\subsection{Visible obligations and candidate retrieval}
Discovery begins with the task condition, the initial observation, and the
current common catalog interface. A lexical query exposes candidate operation
contracts. The method examines their declared prerequisite and effect fields
to identify conditions not currently satisfied. It queries for possible
providers and passes the exposed contracts to a common planner. The search
query is a heuristic for finding relevant contracts; it is not a proof that
conjunctive expansion produces an executable workflow.

\begin{figure}[t]
\centering
\begin{tikzpicture}[
  box/.style={draw,rounded corners=2pt,align=center,font=\small,
    text width=2.65cm,minimum height=1.0cm,inner sep=5pt},
  edge/.style={-{Latex[length=2mm]},line width=0.6pt}]
\node[box] (catalog) at (0,0) {Common current catalog\\and source contracts};
\node[box] (discover) at (3.65,0) {Iterative discovery\\and valid cache reuse};
\node[box] (planner) at (7.3,0) {Common bounded\\state planner};
\node[box] (replay) at (0,-2.0) {Independent replay\\and acceptance};
\node[box] (checks) at (3.65,-2.0) {Exposed-contract\\gap analysis};
\node[box] (execute) at (7.3,-2.0) {Execute found path\\and record outputs};
\draw[edge] (catalog.east) -- (discover.west);
\draw[edge] (discover.east) -- (planner.west);
\draw[edge] (planner.south) -- node[right,font=\scriptsize]{path found} (execute.north);
\draw[edge] (planner.south west) -- (checks.north east);
\draw[edge] (checks.north) -- node[left,font=\scriptsize]{query gaps} (discover.south);
\draw[edge,dashed] (execute.south) -- ++(0,-0.65) -| (replay.south);
\node[font=\scriptsize,fill=white,inner sep=2pt] at (3.65,-3.0) {sealed execution trace; no evaluator feedback to discovery};
\end{tikzpicture}
\caption{Pre-execution discovery and independent acceptance in the implemented
finite profile. A found path is executed once; evaluation does not return
hidden required tools to discovery. The planner-to-gap edge applies when no
path has yet been found in the exposed subset.}
\label{fig:flow}
\Description{The current common catalog supplies iterative discovery, which exposes contracts to a bounded planner. If no path is found, visible gap analysis supplies further discovery queries. A found path is executed once, and its sealed trace is independently replayed without evaluator feedback to discovery.}
\end{figure}
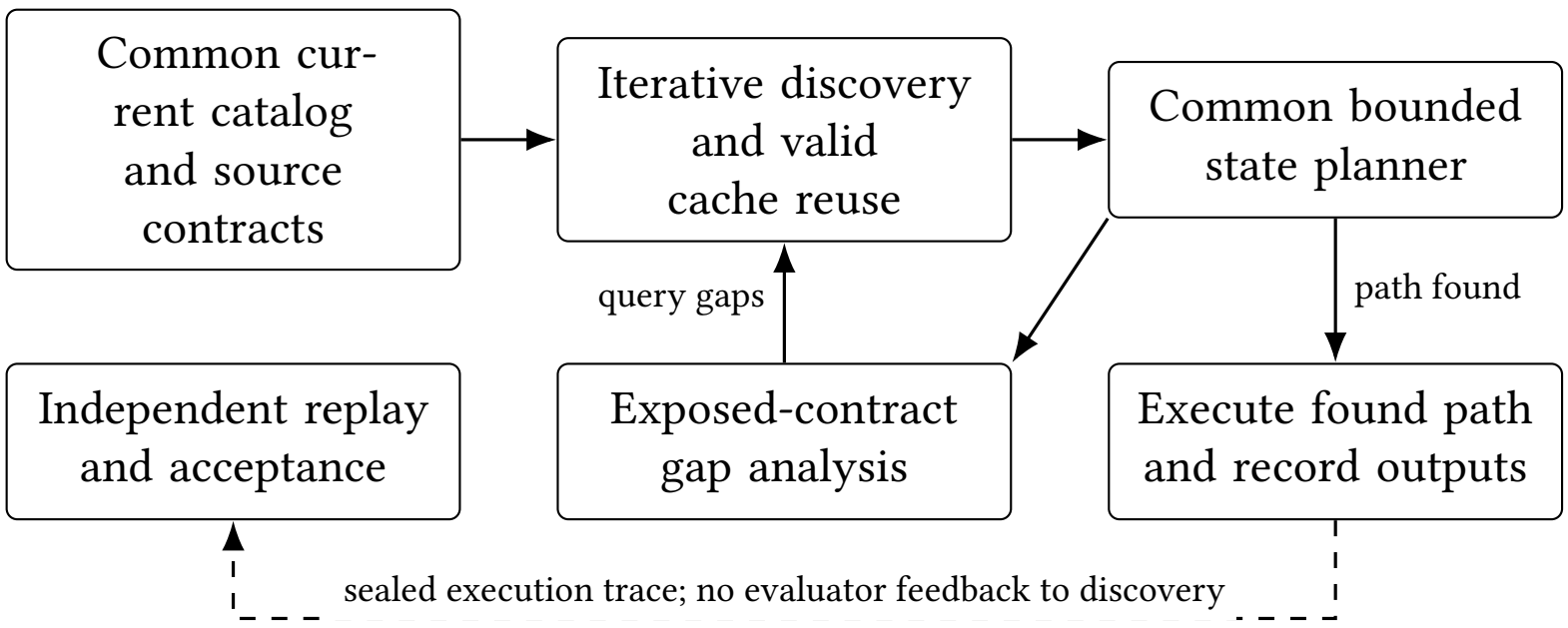

In particular, following every provider of a required fact can over-expand the
set. Different providers can be alternatives, their prerequisites can conflict,
and an action can delete a fact needed later. The implemented planning stage
therefore explores states rather than accepting a union of prerequisite names.
The discovery heuristic can expose several alternatives, but only a plan whose
ordered transitions satisfy the actual contracts can be executed. Discovery is
iterative but precedes execution: once a complete path has been found, the
runtime replays it and ends the phase. Observed outputs are recorded for
acceptance, not fed into an additional discovery loop after an execution
failure. Query history refers to discovery history rather than executed
function-call history. Figure~\ref{fig:flow} separates visible planning checks
from post-execution independent acceptance.

The accurate-contract condition gives every method the same input fields:
identity, version, description, required and forbidden facts, added and deleted
facts, and whether the action produces the protected business effect. This
condition measures discovery and reuse with specified semantics. It does not
measure a language model's ability to extract those semantics from an arbitrary
document. A document-inference condition would require the same source text for
all methods and a separate estimate of contract-extraction errors.

\subsection{A shared bounded planner}
The common planner searches over the exposed contracts and the current state.
For each applicable action it computes the successor state, suppresses repeated
states, and records a candidate path. The implemented fully observable profile
uses breadth-first search with a common action horizon and expansion cap.
Candidate paths share deterministic ordering. The planner excludes a second
protected creation after the business effect is already present. This is an
explicit process constraint shared by every method, not an ability reserved for
incremental repair.

\begin{proposition}[Bounded planning criterion]
For a complete finite, fully observable, deterministic transition model,
exhaustive breadth-first search over the exposed contracts finds a satisfying
path of length at most $H$ if one exists. Failure establishes bounded
infeasibility for that set only when the search is not terminated by an
expansion or resource cap.
\end{proposition}
\begin{proof}
Every applicable successor of a reached state is considered. Breadth-first
ordering first reaches a state at its minimum path depth; revisiting that state
at a greater depth cannot enable a shorter path under a state-based transition
model. All reached states up to depth $H$ are thus explored unless a cap stops
the search. Testing acceptance at each reached state yields the claim. The
argument does not establish infeasibility for unexposed operations or an
incomplete transition model.
\end{proof}

Acceptance includes the process constraint, so states or histories relevant to
that constraint must be represented. The protected-effect marker makes the
single-effect constraint state-based in this implementation: no matrix operation
deletes that marker. If a future operation can erase it, an irreversible effect
counter must be included in the planning state. If a future
constraint depends on an unrepresented history, the state representation must
be extended before applying this criterion.

\subsection{Source-bound reuse}
The discovery cache stores a tool's identity and the contract content from the
previous version. The finite harness keeps complete catalog objects in local
memory and computes binding digests locally. It records a declared inventory of
identities, versions, and digests for accounting; this is not an implemented
remote metadata service. Changed or removed bindings are invalidated. An
unchanged cached contract can be exposed again, but applicability is checked
against the new episode's initial state, not assumed from an earlier plan.
Initial indexing, inventory bytes, retained-description exposure, and
changed-record normalization are charged in their respective ledger fields.
The index-input measure covers normalized records and inventory accounting,
not all full-record reads required to calculate digests or a measured reduction
in network transfer. Digest computation remains part of local elapsed execution.

Source equality is deliberately a narrow reuse rule. It establishes that the
cached contract matches the declared current contract; it does not establish
that a provider's declaration is truthful or that an external service enforces
it. In the finite environment contracts define the transition system. In a
production interface, behavioral validation and trust in the contract source
would be additional assumptions.

\begin{proposition}[Reuse under contract equality]
If a cached operation has the same identity and complete transition contract as
its current counterpart, replaying its applicability and transition computation
on the same current state gives the same result as reading that counterpart
afresh.
\end{proposition}
\begin{proof}
The applicability predicate and state update are functions of the current state
and the contract fields. Equality of these inputs gives equality of both
computations. The statement does not reuse an earlier state, plan acceptance,
or external completion receipt.
\end{proof}

\subsection{Common checks and full rediscovery}
Incremental completion first exposes retained current bindings, then applies
the same gap analysis and discovery loop as a full rediscovery control. Both
can pay for complete-catalog exposure after bounded targeted queries, if the
common budget permits it. Complete-catalog exposure is a legitimate discovery
action, not a hidden answer oracle, and its descriptions and subsequent search
are charged. If this exposure and complete bounded search establish absence of
a solution, the method can return scoped infeasibility. Otherwise it returns
unknown or budget exhaustion.

The comparison separates two potential benefits. Reuse can reduce index refresh
work even when both methods discover the same supporting set. Retaining useful
candidates can also change the number of searches or the timing of discovery.
Neither benefit is inferred from a completion-rate difference alone. Conversely,
the control can match or outperform incremental discovery if the changed
catalog makes retained candidates unhelpful or if reconstruction is cheap.

\subsection{Descriptive controls}
The implemented controls are multi-round lexical retrieval, state-dependency
expansion, cached dependency expansion, history-conditioned retrieval, full
rediscovery, and incremental completion. The lexical control accumulates
observed unmet conditions and previous queries rather than making only a single
top-$k$ query. The state-dependent controls use exposed prerequisite and effect
information. The history-conditioned control additionally incorporates exposed
operation identities into its query. Cached expansion retains valid previous
descriptions without the strong control's complete-catalog fallback. The last
two controls have the same fallback and are the primary paired comparison.

These labels denote the exact procedures implemented in the artifact. They do
not identify reproductions of the training or inference pipelines of DTDR,
TGR, HYSET, or other named predecessors. The primary comparison controls the
discovery implementation; a published system with a different planner, model,
or training procedure would constitute a separately qualified end-to-end
comparison.

\subsection{Resource accounting}
For a lifecycle consisting of initial discovery and one revision, let $D_0$
and $D_1$ denote the charged description exposures, $J_0$ and $J_1$ the index
processing, and $Q_0,Q_1$ the query work. We report these components separately:
\begin{equation}
\mathbf c_{\mathrm{life}}=
\mathbf c_{\mathrm{old}}+\mathbf c_{\mathrm{new}},\qquad
\mathbf c=(J,D,Q,\text{scans},\text{planner work},\text{calls}).
\label{eq:cost}
\end{equation}
The vector prevents an arbitrary conversion of bytes, calls, and computation
into a single favorable score. A cached description reintroduced to the planner
still contributes to exposure. Repeated planner inputs are recorded separately
from first exposure; reading one description repeatedly is not free merely
because its identity is unchanged.

For the full-exposure I--F comparison, the measured changes in index input,
exposure, repeated planner input, queries, scans, planner expansions, and calls
are respectively $(-1{,}784{,}776,13{,}486,75{,}764,-75,-7{,}500,188,0)$ in
their respective units. Thus neither method dominates the other componentwise.
With nonnegative, externally justified unit weights, I would cost less only if
the value of saved index input, queries, and scans exceeds that of the extra
exposure, repeated inputs, and planner expansions. This is a sensitivity
condition, not an estimated deployment price. It also motivates varying the
changed-record fraction and irrelevant text churn separately in a later study;
one revision density cannot establish a universal incremental crossover.

The implementation measures declared serialized UTF-8 index-input and exposure
bytes, query counts, scanned tool
records, planner expansions, and calls. Bytes are not language-model tokens.
The study reports elapsed execution time as a local measurement, not as a
prediction of model inference latency or energy. Independent checking and
analysis are research evaluation work rather than a deployment cost charged to
one discovery method.

\section{Study Design}

\subsection{Finite tasks and version pairs}
The controlled matrix contains three business task structures, six revision
conditions, and four initial-state contexts. Each task structure uses a
specified fact-transition model rather than a company API. Invoice creation,
access provisioning, and shipment scheduling provide interpretable examples.
The structure and source qualification are recorded with the executable cases;
changing a task's vocabulary alone is not counted as a new structure. The
independent structural witness uses the current goal-relevant contracts in the
fixed conjunctive-prerequisite update. The corresponding old goal-relevant
projections need not all be distinct.

The six conditions add conjunctive prerequisites, replace an implementation,
change state-dependent prerequisites, remove an immediate completion receipt,
introduce a prescribed ambiguous-receipt case, or remove all completion paths.
The task goal and authorization policy remain fixed across an old/new pair.
Each version is evaluated from the same declared initial-state context.
Old-version effects are not silently carried into the new execution.

The initial contexts cover an unresolved prerequisite, a known identity, a
collection of already satisfied prerequisites, and a business effect that
already exists but still lacks sufficient evidence. The last context tests
evidence acquisition without a second creation. It is a declared initial state,
not an earlier method's execution outcome. States already satisfying a
prerequisite do not require extra calls just to match a reference sequence.

The catalog includes irrelevant historical-report operations with descriptions
that share useful query terms. Their contracts cannot satisfy the live task.
They are author-generated distractors and are labeled as such. Catalog size
is an interference-pressure condition, not a count of distinct business tasks.
The primary matrix and supplementary budget condition are distinguished
by their frozen configurations and evidence roots.

The catalog contains 100 tools. The primary condition permits at most 100
exposed tools, while the compact condition permits eight. Both use six query
rounds, top-three candidate returns, a ten-action horizon, a 10,000-state
expansion cap per planning attempt, 200,000 exposure bytes per phase, and
400,000 across the lifecycle. These conditions were set before result execution;
they are exposure limits rather than tokenizer budgets.

\subsection{Observable information}
All methods share the authorized catalog, public metadata, operation contracts,
initial observable facts, query interface, deterministic planner, executor, and
acceptance obligations. Catalog version fingerprints are explicit experimental
metadata. A normal MCP schema alone would not supply the transition contracts
used here~\cite{mcp2025tools}. The controlled information condition is therefore
called the accurate-contract profile.

The evaluator has access to complete finite semantics for replay and support
search. Its reference paths, acceptance results, and catalog-wide support
answers are unavailable to methods. Gap analysis uses only exposed contracts
and observed facts. A query can mention a publicly declared missing condition,
but the evaluator cannot respond with the name of a hidden required tool.

The main model is fully observable and deterministic. It evaluates prescribed
receipt conditions as separate cases, rather than an unobserved stochastic
third-party service. A general partially observable policy is defined in
Section~3, but the finite execution results use singleton initial-state beliefs.
This explicit specialization keeps the mechanism result separate from a claim
about learned reasoning under incomplete business information.

\subsection{Execution and budgets}
Each paired row identifies its task, revision block, initial-state variant, and
method, and contains both execution phases. Query rounds, top-$k$ exposure,
action horizon, planner expansion cap, description budget, and total lifecycle
budget are frozen in the configuration. All failures remain in the schedule and
result denominator. A method's inability to fit complete-catalog exposure into
the budget does not convert an unknown case into a correct infeasibility
decision.

Scheduling is deterministically shuffled before outcomes are produced. The
schedule, cases, configuration, implementation files, raw rows, and manifest
are hashed. A new execution creates a new directory and refuses to reuse an
existing evidence root. A source change during execution prevents sealing.
The procedure preserves failures and source identities instead of overwriting
an earlier unfavorable run.

\subsection{Independent replay}
The runtime and independent checker use separate implementations. Replay
reconstructs source-bound exposures, applicable actions, state transitions,
duplicate-effect markers, and terminal conditions. It recomputes each phase's
cost vector and the lifecycle sum. An exposed contract must match the current
catalog rather than merely sharing an operation identity.

Support diagnostics use independent bounded search over the actual exposed
set. Catalog-level feasibility uses complete finite contracts. The checker
distinguishes a correct infeasibility result from an unproven refusal and
records supporting sets separately from actual accepted executions. Integrity
tests mutate claimed success, state transitions, versions, cost fields, schedule
membership, and evidence records. Passing these tests validates the checking
procedure; their count is not added to the scientific case count.

\subsection{Endpoints and interpretation}
The main operational endpoint is joint acceptance of business state and
required evidence. Structural support of the final exposed union is a
diagnostic in the finite model, not retrospective proof of timely execution.
Secondary measures include incorrect infeasibility, unverified completion,
duplicate effects, discovery and planning work, index refresh, and description
exposure. Old and new results are presented separately, and lifecycle costs
include the first discovery phase for cached methods.

The matrix has 18 task-by-revision blocks, with four state variants per block.
Repeated methods and initial-state variants are not independent customer tasks.
We report exact counts for the enumerated finite frame. These counts do not
require a population confidence interval and do not imply a sample of all
enterprise workflows. A later stochastic model study would require a frozen
sampling frame, distinct development and evaluation partitions, and cluster
analysis at the task or catalog-lineage level.

\subsection{Public sources and transfer conditions}
Public sources have two distinct roles. Published retrieval and planning
research motivates controls and definitions. A separately frozen public schema
asset documents interface provenance and licensing. Neither role makes the
author-generated task transitions an upstream benchmark or a real customer's
workflow. The official Petstore source qualification preserves its schema
version, commit, and license~\cite{swagger2025petstore}. No request is made to
the server addresses in that schema.

AppWorld's stateful task evaluation is a useful external target, but protected
task and API asset terms must be respected~\cite{trivedi2024appworld}. The present
results do not pool AppWorld scores, live MCP calls, or local-model outputs with
the finite matrix. Transfer depends on actually qualifying and executing each
additional information and runtime condition, not on counting a source citation
as an external experiment.

\section{Results}

All reported results are reconstructed from the independent acceptance records.
Each budget contains \StudyCaseCount{} contexts, \StudyAssignmentCount{} paired
method records, and \StudyPhaseAssignmentCount{} execution phases. The two
budgets together contain 864 paired records and 1,728 phases over the same 72
contexts. This is not a dataset of 1,728 distinct business tasks. Both frames
have 18 shared task-by-revision blocks.

\subsection{Task completion and structural support}
Table~\ref{tab:main} reports the full-exposure condition. The old catalogs are
feasible in all 72 contexts. State-dependent expansion, cached expansion, full
rediscovery, and incremental completion each accept all 72 old contexts.
Multi-round lexical and history-conditioned retrieval accept 36. These two
controls share the lexical scorer with the other procedures; their observed
difference concerns query and candidate construction under the specified
historical-report interference, not a comparison of learned retrievers.

After revision, 60 contexts remain feasible and 12 have no valid path in the
complete finite catalog. Full rediscovery and incremental completion both
accept all 60 feasible contexts and correctly report finite infeasibility in
the remaining 12. Their total new-version joint acceptance is therefore
60/72, not 72/72. Correct infeasibility is a separate outcome, not completed
business work. State-dependent and cached expansion also accept 60 contexts
but leave the 12 no-path contexts unknown because they do not acquire a
complete-catalog certificate. Lexical and history-conditioned retrieval accept
30 and leave 42 unknown. No method is credited with a business result merely
because it stops searching.

\begin{table}[t]
\centering
\caption{Full-exposure finite matrix. L: multi-round lexical; S: state-dependency
expansion; C: cached expansion; H: history-conditioned retrieval; F: full
rediscovery; I: incremental completion. ``New support'' is retrospective support
of the exposed union. Lifecycle bytes sum declared index input, exposure,
repeated planner input, and query bytes; they are not physical network bytes or
model tokens. Calls include both versions.}
\label{tab:main}
\small
\begin{tabular}{lrrrrr}
\toprule
Method & Old joint & New joint & New support & Lifecycle bytes & Calls \\
\midrule
L & 36/72 & 30/72 & 30/72 & 7322718 & 72 \\
S & 72/72 & 60/72 & 60/72 & 6203440 & 291 \\
C & 72/72 & 60/72 & 60/72 & 4516870 & 291 \\
H & 36/72 & 30/72 & 30/72 & 7233232 & 72 \\
F & 72/72 & 60/72 & 60/72 & 6753735 & 291 \\
I & 72/72 & 60/72 & 60/72 & 5056531 & 291 \\
\bottomrule
\end{tabular}

\end{table}

In this matrix, retrospective support counts match actual joint acceptance for
each method. That equality is an observed property of the shared deterministic
planner and pre-execution discovery procedure. It does not identify these
metrics in general: a different executor could fail to realize an available
path, and interleaved discovery could expose a needed operation too late.
All observed calls satisfy their current exposed contracts, and independent
replay finds no duplicate protected effects or false infeasibility claims.

\subsection{Completion and infeasibility use different evidence}
The no-path conditions demonstrate why subset failure is insufficient to prove
catalog infeasibility. Both strong methods pay for complete-catalog exposure and
exhaustive bounded search in the full-exposure condition. This additional work
supports the 12 scoped infeasibility outcomes. The dependency-expansion controls
reach the same number of completed tasks without acquiring that certificate.
It would be incorrect either to penalize their unknown cases as unsafe claims
or to award them proven-infeasible credit.

The current-state contexts distinguish evidence acquisition from repeated
creation. A business effect already present in the initial state can require a
verification operation, while a sufficiently evidenced new effect can terminate
without further querying. The shared planner prevents a second creation.
Because the receipt condition is declared in the finite contract, this result
concerns finding a prescribed evidence path before execution rather than
discovering recovery tools after an unobserved external timeout.

\subsection{Lifecycle costs have opposing components}
Table~\ref{tab:cost} separates cost components for the primary comparison.
In the full-exposure condition the incremental lifecycle index-input ledger is
3,622,020 bytes, compared with 5,406,796 for full rediscovery, a difference of
1,784,776. Both include the first full index construction and current inventory
accounting. This reduction describes the records re-normalized for the local
index; complete catalog objects are already resident and binding digests are
computed locally. It is not a measurement of avoided reading of every raw
contract or avoided network transfer.

The same comparison increases description exposure by 13,486 bytes and repeated
planner input by 75,764 bytes. Incremental discovery makes 75 fewer queries and
7,500 fewer catalog-record scans, but performs 188 more planner state
expansions. Both methods make 291 calls over the two versions. Reusing useful
information does not imply every resource component decreases: a retained
candidate can appear in several planning attempts even when it saves a later
search.

\begin{table}[t]
\centering
\caption{Lifecycle component totals across 72 version pairs. Byte columns are
separate logical input-accounting components, not unique data volume. Index
input includes declared inventory bytes and normalized records; local digest
reading/computation is not a network-transfer model. F and I share all planning
and execution components.}
\label{tab:cost}
\small
\begin{tabular}{llrrrr}
\toprule
Budget & Method & Index input & Exposure & Planner input & Queries \\
\midrule
main & F & 5,406,796 & 495,917 & 844,735 & 337 \\
main & I & 3,622,020 & 509,403 & 920,499 & 262 \\
compact & F & 5,406,796 & 164,222 & 223,198 & 284 \\
compact & I & 3,622,020 & 183,959 & 264,728 & 232 \\
\bottomrule
\end{tabular}

\end{table}

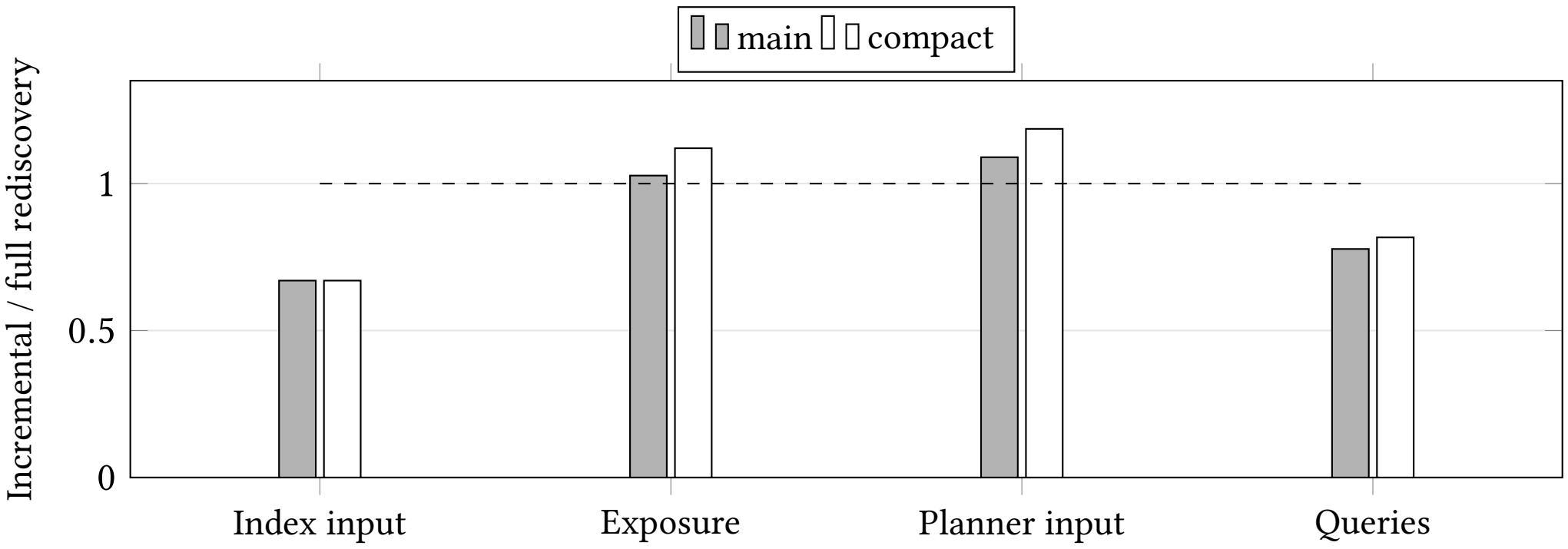
\begin{figure}[t]
\centering
\begin{tikzpicture}
\begin{axis}[
width=\linewidth,height=5.0cm,ybar,bar width=9pt,
ylabel={Incremental / full rediscovery},ymin=0,ymax=1.35,
symbolic x coords={Index input,Exposure,Planner input,Queries},xtick=data,
x tick label style={font=\small},ylabel style={font=\small},
legend style={at={(0.5,1.02)},anchor=south,legend columns=2,font=\small},
ymajorgrids=true,grid style={gray!20},enlarge x limits=0.18]
\addplot[fill=gray!60,draw=black] coordinates {(Index input,0.669901361) (Exposure,1.027194067) (Planner input,1.089689666) (Queries,0.777448071)};
\addlegendentry{main}
\addplot[fill=white,draw=black] coordinates {(Index input,0.669901361) (Exposure,1.120184872) (Planner input,1.186067976) (Queries,0.816901408)};
\addlegendentry{compact}
\draw[dashed] (axis cs:Index input,1) -- (axis cs:Queries,1);
\end{axis}
\end{tikzpicture}
\Description{A grouped bar chart compares incremental completion with full rediscovery. Index-input ratios are about 0.67 in both budgets. Exposure and repeated planner-input ratios exceed one, while query-count ratios are below one. The dashed reference at one denotes equal cost.}
\caption{Incremental/full lifecycle ratios in two exposure conditions. The
dashed line marks equality. The index-input and query components decrease while
exposure and repeated planner inputs increase. The units are logical byte-work
and query counts, not tokenizer cost or live-service traffic.}
\label{fig:cost}
\end{figure}

Summing the four serialized-byte categories gives 5,056,531 for incremental
completion and 6,753,735 for full rediscovery in the full-exposure condition.
This optional aggregate is inspectable in the result table, but it cannot
substitute for the cost vector or establish a universally favorable deployment
trade-off. In particular, it mixes preprocessing input with repeated planner
inputs whose operational costs can differ substantially in a model-based
system. No dollar, energy, or model-token savings are inferred from it.

\subsection{The simple cache separates retention from certification}
Cached expansion is a necessary strong control, not merely an ablation. It uses
the same unchanged-binding retention and changed-record index update as
incremental completion. In the full-exposure frame C and I have identical
old/new completion counts and 291 lifecycle calls, while their serialized-byte
aggregates are 4,516,870 and 5,056,531. The additional 539,661 accounting bytes
accompany I's 12 finite infeasibility certificates; C leaves those cases
unknown. They are not an additional completed task or a unique retention gain.
In the compact frame C and I both complete 35 revised contexts, make 111 calls,
and have the same 4,074,936-byte aggregate. The complete fallback does not
establish a further outcome when it cannot fit the exposure budget.

These observations identify two separate comparison questions. I versus F
measures retention under an equal certificate capability; I versus C measures
the extra complete-catalog capability on top of the same retention policy.
Under an explicitly chosen resource weighting $\mathbf w$, the latter would be
justified by the value of resolving 12 unknown cases only if that value exceeds
$\mathbf w^{\mathsf T}(\mathbf c_I-\mathbf c_C)$. No such weights or deployment
values were measured. Treating every unknown as an error would manufacture a
completion advantage for certification; treating every certificate as ordinary
success would do the same. The proper result retains all three outcomes.

\subsection{The compact condition changes what can be established}
Table~\ref{tab:compact} presents the pre-specified eight-tool exposure cap. Full
rediscovery accepts 34 new contexts and incremental completion accepts 35;
their old-phase acceptance is 48 each. The one-context difference is also
achieved by cached dependency expansion, which accepts 35. Thus the observation
supports the value of retained current candidates in this finite condition, not
a unique success contribution of the complete fallback procedure.

\begin{table}[t]
\centering
\caption{Eight-tool exposure cap, with the same catalog, contexts, common
components, and method labels as Table~\ref{tab:main}. Both strong methods retain
all budget failures in the 72-context denominator. Full-catalog infeasibility is
not certified when complete exposure exceeds the cap.}
\label{tab:compact}
\small
\begin{tabular}{lrrrrr}
\toprule
Method & Old joint & New joint & New support & Lifecycle bytes & Calls \\
\midrule
L & 36/72 & 30/72 & 30/72 & 5866011 & 72 \\
S & 48/72 & 34/72 & 34/72 & 5799501 & 108 \\
C & 48/72 & 35/72 & 35/72 & 4074936 & 111 \\
H & 36/72 & 30/72 & 30/72 & 5849428 & 72 \\
F & 48/72 & 34/72 & 34/72 & 5799501 & 108 \\
I & 48/72 & 35/72 & 35/72 & 4074936 & 111 \\
\bottomrule
\end{tabular}

\end{table}

The 12 genuinely infeasible current catalogs remain part of this denominator.
No method certifies their infeasibility under the compact exposure cap; all
remaining outcomes are budget exhaustion. Full rediscovery has 38 such outcomes
and incremental completion has 37. Catalog-wide feasibility is an evaluator
diagnostic, not a free answer supplied to the methods. Reporting only the 60
feasible contexts, or counting exhaustion as a correct rejection, would change
the meaning of the comparison.

The compact lifecycle comparison retains the same 1,784,776-byte reduction in
index-input accounting, with 19,737 additional exposure bytes and 41,530
additional repeated planner-input bytes. Incremental completion makes three
more calls, associated with realizing the additional finite task path. It makes
52 fewer queries and nine fewer planner expansions. These are exact differences
over this controlled frame, not an estimated population effect or a claim of
statistically significant model improvement.

\subsection{Verification and evidence boundaries}
Independent replay accepts both complete schedules and recomputes every phase,
cost, source binding, and supporting-set diagnostic. Eleven runtime tests and
34 independent qualification and corruption tests pass. These tests do not
increase the case count. The three task structures are distinguished by
unlabeled invariants of goal-relevant current contracts in the pre-specified
conjunctive-prerequisite update; their old goal-relevant projections need not
all differ.

The results contain zero language-model calls, zero external API calls, and
zero executions of native upstream retrieval systems. Petstore is a separately
qualified interface-source candidate and does not enter these case generators.
The counts therefore answer the controlled support, repair, and accounting
questions, while cross-provider, language-model, and live-service transfer
remain separate empirical conditions.

\section{Source-Derived Model and Catalog Study}
\label{sec:current-model-study}
\subsection{Task construction and information controls}
The model layer uses pinned public ticket and trading implementations from BFCL and retail and airline implementations from \texttt{tau2-bench}~\cite{patil2025bfcl,tau2source}. We author finite parameter bindings, requested outcomes, and catalog revisions around those implementations. The resulting units are source-derived tasks with four structures and two upstream lineages. Each old/new phase starts from its declared initial state; its tool calls execute the retained public function bodies through an adapter. The evaluation therefore measures the specified adapted tasks rather than native benchmark scores.

The 32 roots are divided into four development, four calibration, 16 main-test, and eight within-family transfer roots. The held-out allocation is 24 roots $\times$ seven canonical methods $\times$ two planners: 336 lifecycles and 672 old/new phases. Simple caching and incremental completion were found to have identical rules during development and were merged before the formal freeze. This merged condition, full rediscovery, history, state expansion, hybrid, graph-component, and call-history-component controls share parameter bindings and execution semantics.

Qwen3-32B and Llama-3.1-70B-Instruct~\cite{yang2025qwen3,dubey2024llama3} were served through OpenRouter with DeepInfra as the sole provider and fp8 as the required quantization. The host was WSL2 on an Intel i5-8259U with eight logical CPUs and approximately 12\,GB available to WSL; remote accelerator and immutable serving-weight revisions were not exposed by the provider. Source, protocol, request, response, usage, and retry receipts identify the executed configurations. The finite support witness is withheld from planner prompts. Discovery exposes contracts; the model supplies concrete actions, and the executor checks the selected current tools and finite bindings.

\subsection{The reusable contribution and its controls}
Dependency retrieval and set completeness already have direct precedents in TGR and COLT~\cite{gao2025tgr,qu2024colt}. The contribution here is a version- and state-conditioned evaluation of executable support, coupled to lifecycle accounting. An index cache, a support certificate and a successful planner trajectory answer different questions. Table~\ref{tab:offline36-contribution} states which comparisons identify each component.

\begin{table}[tb]\centering\small
\caption{Contribution and comparison matrix. Common authorization, bindings and execution semantics are held fixed; source-derived component controls are adaptations, not native reproductions of cited systems.}
\label{tab:offline36-contribution}
\begin{tabularx}{\linewidth}{@{}p{.20\linewidth}XX@{}}\toprule
Research object & Same-information control & Supported inference\\\midrule
Versioned executable support & Full catalog with the same bounded support check & Distinguishes missing capability, bounded infeasibility and unresolved search.\\
Source-bound index retention & Ordinary cache and full rebuild with current contract checks & Logical indexing work; source-model simple cache and incremental are one canonical condition.\\
Dependency-informed exposure & Graph, history and expansion components with common bindings & Effects of the implemented exposure procedures, not superiority over qualified TGR/DTDR implementations.\\
Completed business task & Shared model, native executor and frozen final-state scorer & Planning and termination outcomes remain separate from existence of a finite supporting path.\\\bottomrule
\end{tabularx}\end{table}

\begin{figure}[tb]\centering
\begin{tikzpicture}[b/.style={draw,rounded corners,align=center,text width=2.05cm,minimum height=12mm,font=\footnotesize},>=Stealth]
\node[b] (a) at (0,0) {Current catalog\\and cached index};
\node[b] (b) at (2.65,0) {Exposed set and\\support check};
\node[b] (c) at (5.3,0) {Model argument\\and action planning};
\node[b] (d) at (7.95,0) {Current native\\execution};
\node[b] (e) at (10.6,0) {Goal retention\\and termination};
\draw[->] (a.east)--(b.west);\draw[->] (b.east)--(c.west);
\draw[->] (c.east)--(d.west);\draw[->] (d.east)--(e.west);
\end{tikzpicture}
\caption{Measured component boundaries. Index reuse changes the first component; an exposed supporting path does not guarantee correct arguments or preserved final state.}
\label{fig:offline36-components}\end{figure}
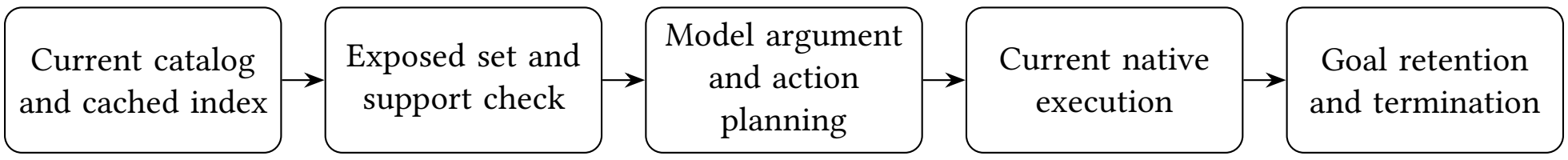

\subsection{Task outcomes and complete cost}
The formal allocation contains 1,008 assigned model calls and 1,010 HTTP attempts, retaining seven protocol failures and one 39,110-token input-cap failure. Every assigned lifecycle remains in its method denominator. The independent author checker reconstructs all 336 lifecycles, 243 rejected actions, and five unsupported infeasibility claims using the public API bodies as normative semantics.

\begin{table}[t]
\centering\small
\caption{Source-derived held-out model study. Each method and model has 24 old/new lifecycles; 21 revised tasks are feasible and three are finite-infeasible. Input tokens include every old, new, and repair call. Index kB are logical indexing input, not network traffic.}
\label{tab:source-model}
\begin{tabular}{@{}llrrrr@{}}\toprule
Model & Method & Goal /24 & Infeasible /3 & Input kTok & Index kB\\
\midrule
Llama & Call-history component & 7 & 0 & 667.3 & 1143.5\\
Llama & Full rediscovery & 6 & 0 & 683.4 & 1143.5\\
Llama & Graph component & 7 & 0 & 672.6 & 1143.5\\
Llama & History & 7 & 0 & 674.0 & 1143.5\\
Llama & Hybrid & 7 & 0 & 661.6 & 1143.5\\
Llama & Cache = incremental & 6 & 0 & 683.4 & 732.6\\
Llama & State expansion & 7 & 0 & 661.4 & 1143.5\\
Qwen & Call-history component & 17 & 0 & 795.9 & 1143.5\\
Qwen & Full rediscovery & 19 & 1 & 833.9 & 1143.5\\
Qwen & Graph component & 21 & 1 & 796.8 & 1143.5\\
Qwen & History & 18 & 1 & 805.0 & 1143.5\\
Qwen & Hybrid & 17 & 1 & 806.1 & 1143.5\\
Qwen & Cache = incremental & 18 & 2 & 842.8 & 732.6\\
Qwen & State expansion & 19 & 1 & 813.7 & 1143.5\\
\bottomrule\end{tabular}
\end{table}

Full rediscovery and the merged cache condition expose support for all 21 feasible revised held-out roots. Qwen completes 19/24 revised goals with full rediscovery and 18/24 with caching; Llama completes 6/24 with both. Correct finite-infeasibility decisions are respectively 1/3 and 2/3 for Qwen and 0/3 for Llama. Graph-component discovery produces 21/24 Qwen completions in this allocation. These counts separate availability of a finite executable path from the planner's actual state transitions.

The merged cache condition reduces lifecycle logical indexing input from 1,143,545 to 732,623 bytes per planner, a 35.93\% reduction. Actual input usage is 842,826 versus 833,907 tokens for Qwen and 683,396 versus 683,395 for Llama. Index reuse thus has a directly measured indexing effect while planner context remains a separate resource. The initial revised-phase requests of cache and full rediscovery are exactly equal within each planner/root pair. Their subsequent outcomes include repeated generation and execution feedback, so the observed completion difference does not identify a change in initial capability exposure.

A retrospective trace inspection also finds goal regression after additional writes: 53 Llama and 15 Qwen revised phases across the repeated seven-method frame. The frozen lifecycle includes a repair/no-op generation even after an earlier action reached the goal. Final-state scoring retains the actual later state, making termination policy part of the operational interpretation.

\subsection{Paired outcomes and trace-level regression}
\label{sec:offline-analysis}
The post-hoc decomposition in Table~\ref{tab:offline36-stages} preserves the frozen final-state endpoint. An ``ever goal'' diagnostic tests exact native-state equality at retained action boundaries against the independently checked goal state. All successful old/new states agree on that target within each of the 24 roots. It is not a counterfactual run with an improved stopping rule and does not replace final-state completion.

\begin{table}[tb]
\centering\small
\caption{Post-hoc revised-phase stage decomposition. Support is the independent initial exposed-support check; ever goal is exact native-state equality at any retained action boundary. Only final goal and correct finite infeasibility are frozen outcomes. Regression is ever goal without final goal.}
\label{tab:offline36-stages}
\begin{tabular}{@{}lrrrrrr@{}}\toprule
Model / discovery & N & Support & Ever goal & Final goal & Regressed & Infeasible\\
\midrule
Llama / full & 24 & 21 & 13 & 6 & 7 & 0\\
Llama / graph & 24 & 21 & 15 & 7 & 8 & 0\\
Llama / cache & 24 & 21 & 13 & 6 & 7 & 0\\
Qwen / full & 24 & 21 & 20 & 19 & 1 & 1\\
Qwen / graph & 24 & 21 & 21 & 21 & 0 & 1\\
Qwen / cache & 24 & 21 & 20 & 18 & 2 & 2\\
\bottomrule\end{tabular}
\end{table}
\begin{table}[tb]
\centering\small
\caption{Post-hoc paired final-goal outcomes for cache versus full rediscovery. Each pair is one held-out root within a planner, including finite-infeasible roots; no paired population test is inferred.}
\label{tab:offline36-pairs}
\begin{tabular}{@{}lrrrrr@{}}\toprule
Model & Pairs & Both & Cache only & Full only & Neither\\
\midrule
Llama & 24 & 6 & 0 & 0 & 18\\
Qwen & 24 & 18 & 0 & 1 & 5\\
\bottomrule\end{tabular}
\end{table}

For Llama, cache and full discovery each expose support on all 21 feasible roots, reach the goal at some boundary in 13/24, and retain it in 6/24. Seven revised phases per condition regress after reaching it. For Qwen, both reach a goal boundary in 20/24; cache retains 18 and full retains 19. The full/cache final-goal pairing has six common successes and no disagreements for Llama, and 18 common successes with one full-only success for Qwen. Thus the indexing contrast is not a demonstrated improvement in planner task quality.

Across all seven repeated method conditions, 53 Llama and 15 Qwen revised phases exhibit this regression. These are correlated phase counts, not 68 independent business tasks. The retained repair/no-op generation can produce further writes after a successful boundary. This establishes a concrete evaluation obligation: retrieval quality should be reported alongside first goal reach, terminal goal retention and correct finite-infeasibility decisions. It does not justify rerating the old episodes as successful, nor prove how a new stop policy would behave on fresh trajectories.

The support counts are also not a nested funnel: state changes after exposure can affect later possibilities, and an action path can be reached through feedback. Unknown or unresolved outcomes retain their identity whenever neither terminal success nor a certified finite-infeasibility decision occurs. This prevents a bounded search failure from becoming an impossibility claim.

\subsection{When retention is worth its work}
Lifecycle cost must retain its units. The source-model index-input saving is 410,922 bytes per planner, while cache planner input increases by 8,919 Qwen tokens and one Llama token. A weighted deployment objective can prefer cache only if the avoided index-processing cost exceeds the extra validation, retained-state maintenance and planner-input costs, with common setup charged to both sides. The experiment supplies the byte/token vector; it does not measure a conversion from index bytes to accelerator time or monetary savings. Because the catalog was already available in memory, these bytes do not represent avoided network transfer.

Likewise, the catalog-cap supplement isolates exposure pressure and logical rebuild work. It is evidence about the supplied scope and finite bindings, not a wall-time scaling law for arbitrary catalogs. A future native-cost study should vary relevant-change fraction, contract size and cache lifetime, retaining the same complete checker and a correctly terminating executor. This would test the crossover condition without inventing a new cache algorithm or granting hidden dependencies to one method.

\begin{table}[tb]
\centering\small
\caption{Post-hoc lifecycle resource difference, cache minus full rediscovery. The two components have different physical units; no price, energy or native indexing-time conversion is measured.}
\label{tab:synthesis36-vector}
\begin{tabular}{@{}lrrr@{}}\toprule
Planner & Lifecycles / method & Index-byte delta & Prompt-token delta\\
\midrule
Llama & 24 & -410922 & 1\\
Qwen & 24 & -410922 & 8919\\
\bottomrule\end{tabular}
\end{table}

A deployment can make its crossover explicit without equating units. Let $c_B$ be cost per logical indexing byte, $c_T$ cost per input token, and $\Delta M$ the unmeasured difference in maintenance and validation cost, all expressed in one declared cost unit. For the retained cache/full pair,
\[
 \Delta C=-410{,}922c_B+d_Tc_T+\Delta M,
 \qquad d_T\in\{8{,}919,1\},
\]
where $d_T$ is 8,919 for Qwen and one for Llama. Cache is cheaper under that objective precisely when $\Delta C<0$. This is an accounting condition, not a fitted price or measured latency/energy result. In the two measured resource components neither method strictly dominates: indexing decreases while input tokens increase, with the one-token Llama difference practically near equality. Task completion and bounded-infeasibility decisions remain separately reported constraints, not quantities silently exchanged for a resource saving.

\subsection{Catalog-cap supplement}
A separate CPU-only supplement combines genuine contracts from the four source families with explicit authored scope namespaces. Catalogs contain about 59 tools; only the active scope's finite bindings are executable. The 32 roots, two revision variants, two caps (24 and 64), and two canonical methods produce 256 lifecycles. Both methods complete all 32 unchanged revised tasks and the 20 feasible operation-change tasks at either cap. At cap 24, full rediscovery exposes a mean of 12 tools and caching 24. Rebuilding the revised index processes 2,895,241 logical bytes after reachable-operation changes, versus 44,601 with caching. Shared encoder and support caches are recorded, so this supplement reports logical index reuse and native replay rather than an independent wall-time comparison. It adds exposure pressure without increasing the number of independent source families.

\section{Implications for Tool-Using Systems}

\subsection{Discovery is a capability-selection decision}
The operational question is whether the selected capabilities can support the
task under current conditions. Similarity is useful for finding an entry point,
but a relevant primary operation can lack an applicable provider or completion
path. A discovery service should therefore expose the distinction between
relevance, estimated dependencies, and verified finite support. Presenting
these as separate signals allows an executor to seek more information without
asserting that relevance alone implies completion.

State conditions also constrain how a dependency is interpreted. A lookup
operation is necessary only when the required identifier is not already valid
and available. A query operation is necessary only when the task's completion
evidence is not otherwise sufficient. Adding every potentially useful operation
can consume the same description budget that discovery aims to save. Correct
dependency handling includes avoiding irrelevant prerequisites, not just adding
more tools.

\subsection{A version fingerprint is not a business proof}
Fingerprint equality can justify reuse of a published description. It cannot
prove that the described service behaves as declared. Schema-compatible
changes can still alter business behavior, and external services can have
unmodeled consistency or failure conditions. The accurate-contract profile
deliberately separates these issues: contract correctness is an input
assumption, while discovery and stateful execution are evaluated within it.

A deployment with less complete metadata should preserve uncertainty. An
inferred prerequisite can guide a query without being presented as a certified
condition. Conversely, a failed search in incomplete documentation should not
be advertised as proof that a business request is impossible. Explicit
unknown and budget outcomes make such distinctions available to the surrounding
workflow, including a human review step when warranted.

\subsection{Cost savings require a lifecycle denominator}
An incremental cache has a setup cost. Evaluating only its later repair phase
can omit the work that made reuse possible. A fair comparison includes initial
catalog processing, previous discovery, metadata checks, changed-description
processing, and current execution. It should distinguish reusing an index from
reducing descriptions supplied repeatedly to a planner.

Likewise, counting unique tool descriptions is insufficient for a language
model that reads the same descriptions multiple times. The current artifact
records repeated planner-input bytes as well as exposure bytes. The completed model layer reports actual request usage alongside those counters. Its near-equal or greater planner input under caching shows why index-byte savings cannot be converted into token, price, or energy savings.

\subsection{Recovery discovery and recovery policy}
Including a status operation required by a prescribed missing-receipt contract can provide a
legal completion path without repeating a business effect. That is a
capability-support observation. It is different from optimizing recovery
decisions across arbitrary third-party services with limited querying,
idempotency, or compensation support. The finite model specifies which
transition committed and which evidence operation can establish its outcome.
It does not promise exactly-once behavior for an unspecified external API.

The distinction is useful in system composition. Discovery can return the
operations needed for a known recovery branch, while a recovery coordinator
decides whether the branch's evidence assumptions hold. An implementation that
cannot verify those assumptions should retain an unresolved outcome rather
than constructing an optimistic retry path.

\subsection{Authorization and program adaptation remain separate}
Holding authorization fixed is essential to the interpretation of this study.
If one method can access a useful operation that another cannot, their
completion difference may reflect permissions instead of retrieval. Every
control therefore operates over the same available authorized catalog. A
removed implementation can be replaced only with a currently authorized
alternative.

Tool-set repair also differs from repairing argument-binding code or changing
business rules. The planner and binding semantics here are common. A method
that changes them would answer an end-to-end program-adaptation question and
require a different controlled comparison. The component boundary makes it
possible to reuse a common executor while evaluating discovery. Initial support,
planner feedback, termination and final-state acceptance must still be examined
separately before attributing a completion difference to discovery or reuse.

\subsection{Independent contribution and a falsifiable extension}
The explicit support/certificate boundary identifies what the implemented
combination adds to ordinary caching: resolution of unknown outcomes when a
complete bounded check is affordable. The lifecycle measurement separately
identifies the opposing costs of retention. These findings build on the
dependency retrieval, service composition, and incremental search foundations
reviewed in Section~2. The public-source model layer and its reachable-operation supplement extend these checks with new denominators. Additional text-only churn and witness-preserving revisions would further separate description change from capability change. It must retain both C and F: otherwise
the benefit of ordinary caching and the value of a complete finite certificate
remain confounded with the proposed combination.

Tool discovery is also distinct from revision of an agent's existing answer or
memory, and from permission or irreversible-commit recovery. Here the task and
authorization remain fixed; the measured object is the currently available
capability set. The resulting research question is when retention and
certification each pay for their own work. The development-time equivalence of simple caching and I is retained as a merged canonical method in the source-derived layer. Completion and operational cost remain separate endpoints.

\subsection{Conditions for broader evaluation}
Broader evaluation should cross three independent axes: information quality,
catalog provenance, and executor. The accurate-contract finite profile can
establish transition-level properties. Publicly sourced tasks can examine
provider and catalog variation. Natural-language agents can test whether
retrieval and repair remain useful when descriptions, planning, and argument
generation have estimation errors. These axes should retain separate
denominators and source labels.

Model-family replication is valuable when it actually exercises the model's
discovery and execution behavior. Replaying deterministic results through a
model transport does not supply such evidence. Similarly, adding many public
tool descriptions as distractors is a catalog-pressure test, not a collection
of naturally revised enterprise tasks. The release materials specify these
conditions so that a later experiment can extend the evidence without changing
the meaning of the finite or source-derived results.

\section{Validity and Scope}

\paragraph{Construct validity.}
The acceptance predicate covers declared business and evidence conditions, not
an agent's verbal success statement. The transition contracts and initial facts
determine the finite model. Missing predicates can omit real requirements;
accordingly the results refer to this specified model rather than an
unrestricted business domain. Support potential, actual acceptance, reference
coverage, and description exposure remain separate constructs.

\paragraph{Information fairness.}
The complete-contract profile intentionally supplies accurate semantics to all
controls. This allows a controlled discovery comparison but does not measure
contract inference. The evaluator's catalog-wide support search is withheld
from discovery. Catalog fingerprints and metadata are shared and charged, so
incremental discovery does not receive a private change oracle. The model study preserves these access boundaries; its contracts are author-bound to public implementations, not inferred from private enterprise metadata.

\paragraph{Internal validity.}
The planner, executor, acceptance goal, scheduling rule, and resource caps are
common across methods. Each new phase starts from its specified state.
Independent replay checks source bindings, action ordering, state updates,
duplicate effects, outcomes, and costs. Its implementation independence reduces
shared-code mistakes but does not establish that the chosen task semantics
exhaust real enterprise behavior. Mutation tests assess whether the verifier
detects specified corruptions, not the external validity of the task frame.

\paragraph{Statistical validity.}
The design enumerates a finite controlled matrix. State variants share a
revision block, and method runs share tasks. Exact finite-frame counts are
reported without recasting these repetitions as independent customers or
inferring a business-population significance claim. Additional budget
configurations remain separate evaluation conditions. Configuration choice and
test filtering after outcomes would invalidate a claimed confirmatory model
study; they are not used to turn these mechanism results into such a study.

\paragraph{External validity.}
The finite executor is deterministic; the source-derived study adds actual model-generated actions over public function bodies. Both use fully observable initial state and revisions between phases. Public interface qualification is not
a live-system success result. The model study records provider failures and generated tool arguments. Natural contract inference, concurrent authorization changes, and customer traces are separate application settings. The finite profile
provides a reproducible comparison boundary for such extensions.

\paragraph{Measurement validity.}
Serialized UTF-8 bytes and planner expansions are directly measured units.
In that layer they are not substitutes for tokens, monetary charges, or energy; actual request usage in the separate model layer is reported in its own units. Local elapsed time depends on implementation and hardware. Setup,
repeated planner inputs, cached exposure, and evaluator time are not silently
collapsed into one favorable number. The retained record permits recomputation
of alternative cost views with their assumptions explicit.

\paragraph{Source and publication boundaries.}
Tasks are author-generated finite business abstractions. Public sources are
identified by their actual license and provenance role. No production catalog,
customer trajectory, private company implementation, or unpublished companion
manuscript is a study input. Public release uses an explicit allowlist rather
than an archive of the working directory. A citation to a published system does
not imply permission to redistribute its datasets or a reproduction of its
unexecuted pipeline.

\section{Conclusion}
Post-hoc pairing finds identical cache/full successful roots under Llama and one full-only successful root under Qwen. Retained traces also expose goal regression after an earlier successful state. Reporting support, first reach, final retention and finite infeasibility together supplies a reusable evaluation discipline for evolving tool systems, rather than treating a relevant tool set or cached index as completed execution.

Dependency-complete discovery asks whether the exposed current capabilities support the requested business outcome and its completion evidence. The finite and public-source-derived studies make this obligation executable through explicit state, version, and support semantics. In the model frame, full rediscovery and cached incremental completion expose every feasible revised path, while actual goal completion remains dependent on model-produced actions and termination. Caching reduces indexing input by 35.93\% without a corresponding planner-token reduction. The larger mixed-scope CPU panel retains equal feasible completion under 24- and 64-tool exposure caps. Together, these results identify where current-candidate reuse saves work and where finite certification, model planning, and final-state validation impose separate obligations.

\bibliographystyle{ACM-Reference-Format}
\bibliography{references}
\appendix
\section{Finite Semantics and Interpretation}

\subsection{Contract transition}
A state is a finite set of facts $s$. For a tool $a$, let $R_a$ be required facts,
$N_a$ forbidden facts, $A_a$ additions, and $D_a$ deletions. Applicability and
transition are
\begin{align}
\operatorname{Applicable}(a,s)&\iff R_a\subseteq s\ \land\ N_a\cap s=\varnothing,\\
\operatorname{Next}(a,s)&=(s\setminus D_a)\cup A_a.
\end{align}
An inapplicable action cannot be credited as a successful transition. If an
operation is marked as a protected business effect and the completed-effect
fact is already present, another creation is excluded by the shared process
constraint. Evidence acquisition can still be applicable.

The final goal is a conjunction of the business-completion and evidence facts.
These facts have distinct roles. An action can establish completion without
establishing evidence, or evidence can be acquired for an effect present in the
initial state. A text response saying ``completed'' establishes neither fact by
itself. In the finite model the state transition and observation rules define
their meaning.

\subsection{Conjunctions and alternatives}
A conjunction of prerequisites requires all facts to hold at the action's
execution time. An alternative is a choice between different applicable paths
that establish the required condition. A dependency query can mention several
possible providers, but the final plan need not call every provider.

The distinction matters when a provider deletes a resource, when two providers
have mutually incompatible prerequisites, or when an already satisfied fact
makes a provider redundant. Ordinary transitive reachability over predicate
names loses these constraints. The state search and execution replay preserve
them. Tests for cycles, deletion, and incompatible conditions qualify these
software paths independently of the measured task matrix.

\subsection{The scope of infeasibility}
For an exposed set, a failed bounded search establishes no path within that set
only if exploration is complete within the declared horizon. For the common
catalog, this conclusion additionally requires that all current operations have
been exposed and their contracts are complete. An unknown description or a
resource cap leaves the outcome unresolved.

This scope is narrower than arbitrary program equivalence or open-world
nonexistence. It is enough to classify the finite no-path controls and to
prevent methods from earning credit for an unsupported impossibility statement.
In a real catalog, undeclared dependencies and asynchronous effects can make
the same finite proof inapplicable without falsifying its within-model result.

\subsection{Revision bindings}
The artifact associates each catalog identity with a version and canonical
content digest. A cached record is retained only if it matches the current
binding. Removal, prerequisite change, or evidence-effect change invalidates
the old record. The new phase's cost includes current metadata and any changed
record processing.

Independent replay checks the exposed record against the actual current
catalog. It checks that a tool was exposed before use and that a retained record
matches both its predecessor and current source. A later current-version record
cannot validate an earlier obsolete call. This temporal check makes the trace
more informative than a final unordered list of tool identities.

\subsection{What a revision must preserve for a witness to survive}
Let $\pi$ witness support under an old catalog for a fixed initial observation,
task, authorization, horizon, and environmental frame. If every operation used
by that policy retains its identity, applicability, transitions, observations,
and process-relevant effects in the new catalog, the same policy remains a
witness. Induction over each public history gives identical applicable actions
and successor observations; the fixed acceptance predicate then has the same
value. Changes outside this policy's reachable contract footprint need not
invalidate its support. This is a preservation criterion, not a new search
algorithm or an implemented general equivalence checker.

Full-record digest equality is sufficient but more conservative. A description
edit with unchanged operational semantics can change retrieval ranking or cause
cache invalidation without destroying the old witness. Conversely, unchanged
tool names, schema types, or task labels cannot preserve a witness when a
precondition or evidence effect changes. A new initial observation also requires
fresh applicability analysis even if all contracts are unchanged. The current
artifact checks complete record equality, not this finer semantic footprint;
a future text-churn control must charge any semantic comparison and expose its
assumptions to all methods rather than grant the candidate free equivalence.

\subsection{General observations and the implemented specialization}
Equation~\eqref{eq:support} uses a compatible-state set to avoid tailoring a
policy to hidden state. If two possible initial states produce the same public
observation, one policy must handle both using later observations. Testing each
state with a separate omniscient plan is not a partial-observation policy test.

The main experiment specializes this definition to a completely observed finite
state. Its prescribed receipt-loss context does not turn that specialization
into a hidden-effect service. It tests whether the available contracts include
an evidence path while the business-effect state is specified. A genuinely
unobserved committed-or-not-committed outcome would require a belief-state
executor and a corresponding independent policy evaluator.

\section{Reproduction and Source Roles}

The reproduction artifact consists of the finite scenario generator, discovery
and execution runtime, independent checker, analysis program, software tests,
frozen configurations, schedule, source and output digests, and raw paired
records. Re-execution creates a new evidence root rather than replacing a
sealed run. The independent checker verifies the complete scheduled frame
before result generation.

The paper-source package and the reproduction package serve different
purposes. The former contains the paper's explicit TeX, bibliography, generated
table, and figure closure. The latter contains authorized research code and
evidence necessary to recompute the reported finite results. Working notes,
private collaboration records, machine-specific paths, protected upstream task
material, and company software are excluded from both. No anonymous or
unavailable repository is described as an already public release.

The source audit records formal publication status and the function of each
citation in the argument. Formal proceedings are used for bibliographic
identity when available; an author preprint used for technical detail is not
counted as an additional work. Engineering specifications and model cards are
not counted as peer-reviewed research to inflate the bibliography ratio.

The official Petstore schema qualification records the upstream revision,
schema digest, schema version, operation identifiers, and source license. Its
server addresses are data, not an instruction to contact a service. The asset
qualifies public interface metadata only. AppWorld and other task assets must
meet their own redistribution and execution conditions before entering a
separate external experiment.

The completed source-derived model study and CPU catalog-cap supplement have separate freezes and assignment identities (Section~\ref{sec:current-model-study}). The actual model configuration uses two remote fp8 families, 24 held-out roots, seven canonical methods, and 1,008 assigned model calls; the earlier local 7--9B planning estimate is not an observed runtime or the executed sample size. The CPU supplement adds 256 lifecycles without adding model generations or independent source roots. Archived attempts and development equivalence checks remain separate from the formal allocation.

The authors retain the frozen source snapshots, request/response receipts, usage records, and offline reconstruction checks. The manuscript release provides paper sources and aggregate study data; it does not distribute private review records, model weights, or a research-code repository. Public upstream implementations retain their own licenses. Replaying the retained records and generating new model outputs are distinct operations: the latter additionally depends on the named serving configuration and provider availability.

\paragraph{Minimal diagnostic review candidate.} A separately allowlisted local candidate contains pseudonymized diagnostic records, metric definitions, expected aggregates, file hashes and a standard-library recomputation script. It recomputes the descriptive tables from those extracted fields without model calls. It is not a public repository, does not reproduce native execution or verify the original meaning of omitted payloads, and does not substitute for the retained source and response receipts. Company code, customer data, account identifiers and prompts are excluded. Dissemination remains a separate author decision.

\end{document}